\documentclass[11pt]{article}
\usepackage[preprint]{acl}
\usepackage{times,latexsym}
\usepackage[T1]{fontenc}
\usepackage[utf8]{inputenc}
\usepackage{microtype}
\usepackage{amsmath,amssymb,booktabs,graphicx,tikz,array,longtable}
\usepackage{placeins,pdflscape,multicol}
\usetikzlibrary{positioning,arrows.meta,calc}
\hypersetup{pdftitle={Mathformer: Controlled Agentic Reasoning for Real-world Autoformalization},pdfauthor={Danilo Gusicuma, Lan Zhang, Xin Quan, André Freitas}}
\title{Mathformer: Controlled Agentic Reasoning \\ for Real-world Autoformalization}
\newcommand{\affmark}[1]{\textsuperscript{\normalfont #1}}
\author{Danilo Gusicuma\affmark{1,3},\quad Lan Zhang\affmark{2},\quad
 Xin Quan\affmark{1,2},\quad André Freitas\affmark{1,2}\\[3pt]
 {\normalfont\affmark{1}Idiap Research Institute, Switzerland}\\
 {\normalfont\affmark{2}Department of Computer Science, University of Manchester, United Kingdom}\\
 {\normalfont\affmark{3}École polytechnique fédérale de Lausanne (EPFL), Switzerland}\\
 {\normalsize\normalfont\href{mailto:andre.freitas@idiap.ch}{\textcolor{black}{\texttt{andre.freitas@idiap.ch}}}}}
\date{}
\begin{document}
\maketitle
\begin{abstract}
Mathematical proofs are mostly communicated in textbooks and papers, where a single argument can depend on definitions introduced several sections earlier, results cited from other work, and intermediate steps left to the reader. Autoformalizing such a proof requires reconstructing those dependencies, deciding which formal objects capture the author’s meaning, and establishing the claim under the intended assumptions. To address the problem of real-world autoformalization, we present Mathformer, a framework for controlled agentic reasoning targeting complex autoformalizations. Its 16 workflows specify 302 reasoning and control steps coordinating over 180 skills. The workflows communicate through the artifacts and judgments they exchange, from source-linked proof obligations and library bindings to checked derivations and critic findings. Across Wikipedia articles and ICML papers, Mathformer surpassed the same-model, single-call baseline by 44 percentage points in strict Lean compilation rate.
\end{abstract}

\section{Introduction}

Mathematical proofs are usually communicated in textbooks and papers. A short
argument can invoke a definition from an earlier section, appeal to a result
proved elsewhere, and leave the reader to recognize that its hypotheses hold
in the present setting. A mathematician can follow such an argument by
reconstructing the dependencies that the author leaves implicit.

Autoformalization makes these dependencies explicit in the language of a
target proof assistant. It requires recovering the definitions and assumptions
in force, aligning the author's terminology with declarations in the formal
library, and connecting each proof step to the premises and prior results
that justify it. Closing a gap can itself require formalizing intermediate
results and tracing their dependencies back to source assumptions and
grounded library declarations. The resulting derivation must establish the
original claim under its intended assumptions.

This process requires the coordination of generative inference, deterministic
checks, symbolic reasoning, and formal verification. The architectural
challenge is to compose these specialized skills at inference time while
maintaining a shared account of the mathematical dependencies, the judgments
already established, and the obligations that remain open (Figure~\ref{fig:architecture}).

We present \textbf{Mathformer}, an open-source, documented, and extensible
framework for controlled agentic reasoning over mathematical documents.
Its 16 workflows comprise 302 reasoning and control steps, allowing autoformalization in formal (Lean and Isabelle) and algebraic representations (Sympy). Users can
adapt the framework to different autoformalization tasks by composing
existing skills, adding specialized reasoning functions, and specifying
the criteria by which a workflow evaluates its outputs.

The paper makes three contributions:
\begin{itemize}
    \item We formalize autoformalization as two coupled inference cycles:
    an \emph{interpretation cycle} that establishes a candidate formal
    reading of the source and a \emph{proof cycle} that constructs and
    checks a derivation for that reading.
    \item We provide a reusable architecture that combines library grounding
    and prover feedback with explicit critics of source correspondence.
    Their findings guide whether to revise the statement, its library
    bindings, or its proof.
    \item We evaluate the complete workflow on Wikipedia articles and ICML
    papers. At a higher inference cost, Mathformer surpasses single-call
    generation with the same model by 44 percentage points in strict Lean
    compilation rate.
\end{itemize}

\section{Coordinating inference in autoformalization}
\label{sec:inference}

For each step of an informal proof, Mathformer resolves which definitions, hypotheses, and earlier results justify it. These constitute \emph{mathematical dependencies} for each step. When a step relies on an intermediate lemma, the system records the assumptions under which that lemma must hold and traces its proof back to those assumptions and the formal library.

\subsection{Representing the argument and its dependencies}

Let $u$ be a passage in a mathematical document and $K$ the available Lean
environment. An interpretation $h$ identifies the objects, assumptions,
conclusion, and dependencies attributed to $u$. A grounding $g$ associates
the mathematical terms in that reading with formal declarations and the
imports that make them available. $h$ and $g$ yield a candidate
statement $\varphi$ in a local context $\Gamma$. Two judgments govern its use:
\[
  u \mathrel{\simeq_e} (\Gamma,\varphi)
  \qquad\qquad
  K[g],\Gamma \vdash p:\varphi .
\]
The first records a reviewer's or critic's assessment, supported by evidence
$e$, that the statement preserves the source claim. The second states that
Lean checks the proof $p$ at that target in the selected environment.
The first judgment can be reconsidered even when the second holds.

Intermediate results carry the same requirement. If a proof of $\varphi$
uses a lemma $\psi$, the system must establish why $\psi$ is available at
the point of use. It may be a source assumption in $\Gamma$, an instance
of a library result whose hypotheses can be discharged, or a lemma requiring
its own derivation. In the last case, deriving $\psi$ under $\Gamma$ and
deriving $\varphi$ under $\Gamma,\psi$ justify $\varphi$ under the
original assumptions. Leaving $\psi$ unproved changes what the argument
establishes. A dependency is resolved once its justification is available under the
assumptions in scope. Until then, the intermediate claim remains unproved.

\paragraph{Shared inference state.}
At version $t$, the state
$s_t^u=(u,h_t,g_t,L_t,O_t,J_t)$ links the passage, interpretation, and
bindings to the formal artifact $L_t$, the status of its dependencies $O_t$,
and the judgments $J_t$ recorded for that version. A skill receives the
relevant part of this state and returns an artifact or finding that another
skill can use. This interface lets generative skills propose readings and
derivations, deterministic procedures resolve references in a fixed library,
symbolic procedures operate on the explicit goals and premises, and the proof assistant
check the resulting proof terms. The controller
can therefore distinguish a judgment about a library declaration from a
judgment about its use in a particular claim.

\begin{figure*}[t]
\centering
\includegraphics[width=\linewidth,trim=0bp 114bp 0bp 70bp,clip]{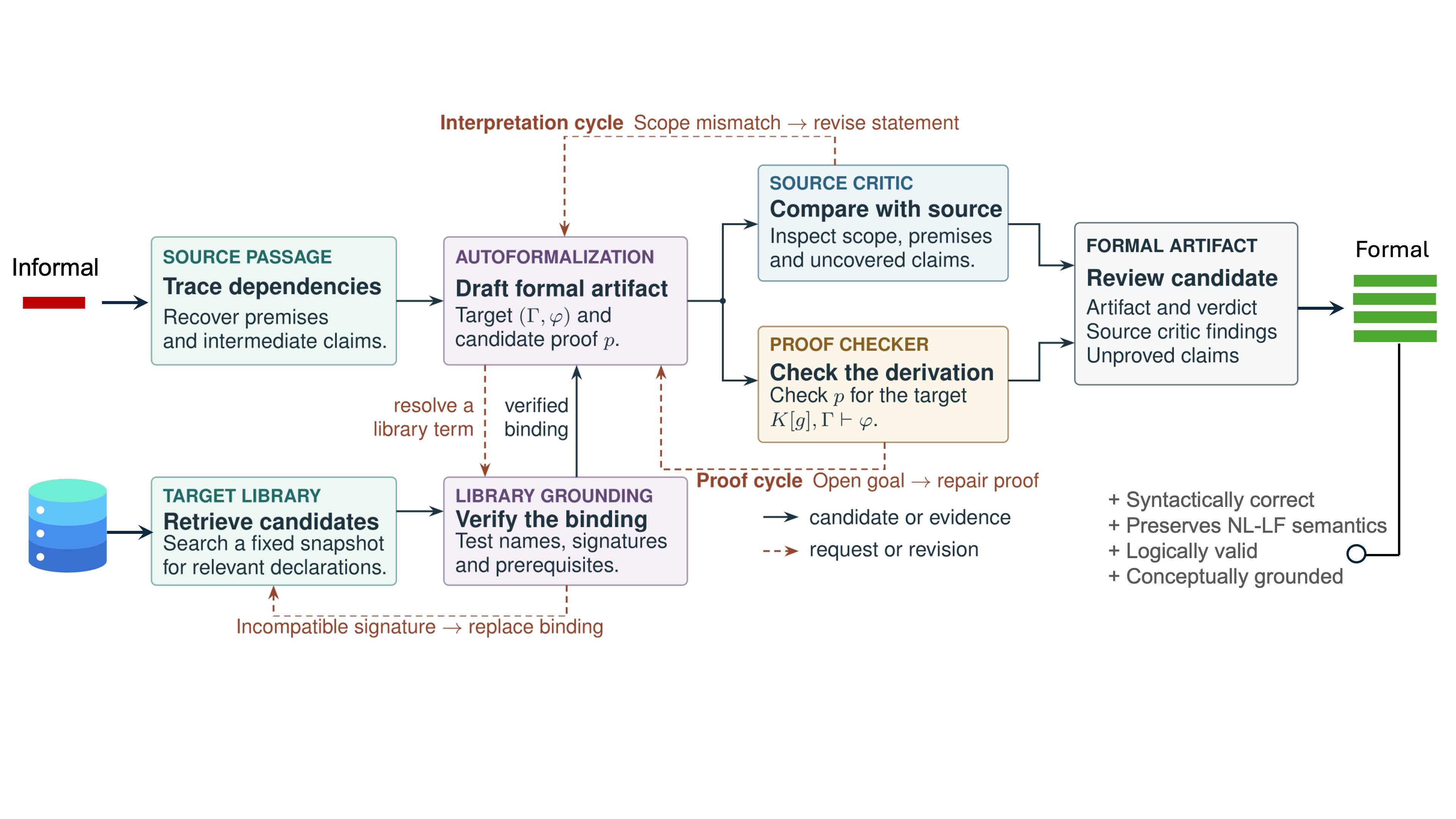}
\caption{\textbf{Mathformer autoformalization framework.} Informal mathematical passages are transformed into formal artifacts through dependency tracing, library grounding, and iterative refinement guided by semantic review and formal proof verification.}
\label{fig:architecture}
\end{figure*}

\subsection{Coordinating interpretation and proof}
\label{sec:method}

\paragraph{Interpretation cycle.}
The first cycle reconstructs the claim to be proved. It proposes bindings
and implicit premises that explain the passage, then tests that reading
against surrounding definitions and the dependencies of the argument.
Library grounding begins with the identification of target concepts which must be library grounded. Retrieval supplies candidate declarations, checking their types and required imports
establishes which are available.

\paragraph{Proof cycle.}
For a fixed $K[g]$, $\Gamma$, and $\varphi$, the second cycle selects
premises, constructs a derivation, and submits it to the proof assitant. Applying a lemma can reduce the original goal to subgoals corresponding
to the lemma's hypotheses. Proving each subgoal completes that step. A prover diagnostic identifies where the
current attempt fails. When the target and its bindings are supported,
that evidence guides a revision of the proof. A change to the statement
or its library interpretation requires checking the affected derivation
again.

\paragraph{Critics and revision.}
Multiple critic agents specifies the criterion, the artifacts to compare, and the
evidence to return. A critic for hypothesis preservation compares each
formal premise with the anchored passage and its dependencies, recording
a justification, a discrepancy, or an unresolved match. Quantifier scope
and the conclusion can be assessed in the same way. These judgments serve
as evaluation proxies for completeness and semantic preservation. A further reverse informalization step supports the semantic preservation checks. 

Figure~\ref{fig:architecture} shows how the controller uses these findings.
An open goal identifies a missing derivation. Deciding where to revise
requires a further judgment: does the goal follow from the intended premises,
or did the proposed binding introduce an unsupported requirement? The
former calls for proof construction. The latter calls for reviewing the
binding against the source. If that review uncovers a discrepancy in the
claim itself, the interpretation cycle revises the statement. Any proof that used the earlier statement must then be checked again. Under the proposed acceptance policy, every required dependency must be justified and each required check must pass. 

\paragraph{Architecture.}
Mathformer's is organized as a controlled agentic reasoning system, where most of the steps are statically defined via well-defined compositions of reasoning operations and refinement loops are invoked dynamically. 16 distinct workflows define clear entry points, referencing 180 specialized skills, accounting for 302 declared specialized steps. A workflow can be adapted by changing which skill establishes an intermediate result, which evidence a critic requests, or which findings trigger
refinement loops. Appendix~\ref{app:contracts} specifies the stage interfaces. The \href{https://github.com/idiap/mathformer}{project repository} provides the complete skill catalogue and workflow diagrams.

\paragraph{Software.} Mathformer is an extensible open-source framework distributed under the MIT License. The framework is cross platform and can be integrated within current agentic frameworks as direct agent/skills or via an associated MCP service. A port of the framework under the Lunar agentic management interface is available.

\begin{figure*}[t]
\centering
\includegraphics[width=.9\linewidth,trim={0bp 315bp 0bp 4bp},clip]{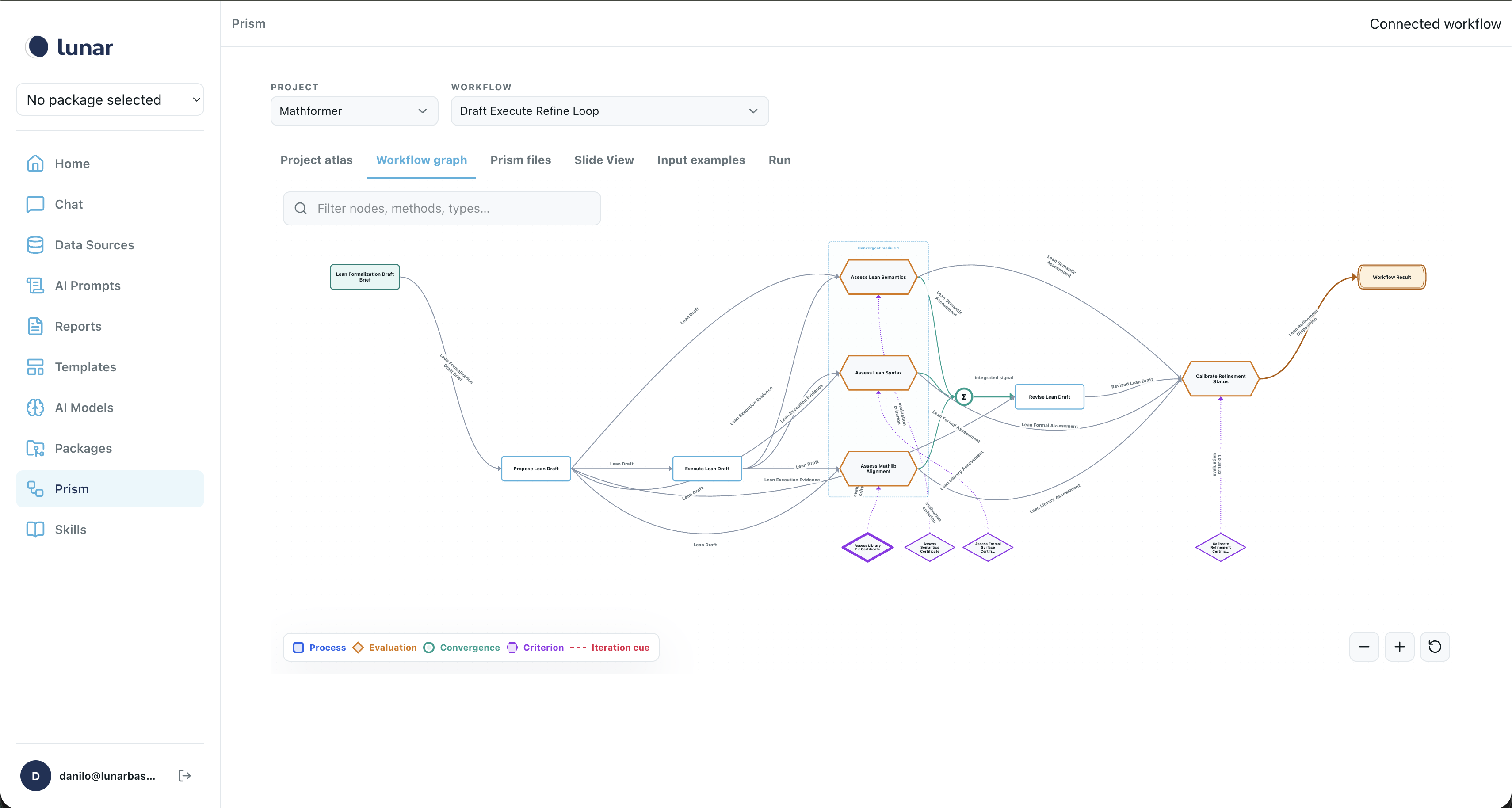} \caption{\textbf{Mathformer.} Interactive visualization of the draft--execute--refine workflow, showing reasoning operations, evaluation criteria, artifact dependencies, and refinement decisions.}
\end{figure*}

\subsection{Grounding controls and evaluation proxies}\label{sec:grounding-controls}
\paragraph{From a passage to a proof obligation.}
The readiness workflow asks what a reader would have to supply before a claim could be stated in Lean. It locates the claim in the document, retrieves the results on which its argument depends, and expands the omitted steps. Two reviews ask different questions: does the expansion cover those dependencies, and do the symbols still denote the objects bound in the source? Their findings inform the decision to reuse an existing formalization or prepare a new draft. An inferred premise with no identified justification remains an obligation.

\paragraph{Choosing a library binding.}
Grounding starts with the mathematical role a declaration must play. Given that role and a fixed mathlib snapshot, the workflow retrieves candidates and checks their declarations. It then asks which parts of the demand the candidates cover and which imports make the selected APIs available. A resolved identifier settles availability. Whether its hypotheses and conclusion fit the source determines whether the drafter can use it directly or still needs a supporting lemma.

\paragraph{Writing a critic as an evaluation proxy.}
A critic specifies a question about a candidate, the evidence to inspect, and the finding to return. Consider preservation of hypotheses. Give the critic the anchored source claim, its surrounding definitions, and the hypotheses of the proposed declaration. Ask it to match each formal hypothesis to a passage or an explicit dependency and to identify any added restriction. Record the hypothesis, the supporting span or discrepancy, and a judgment of pass, fail, or unknown. A reverse informalization can expose an overlooked restriction for review. Agreement supplies evidence for this criterion; quantifier scope and the conclusion require their own comparisons.

\paragraph{Diagnosing a revision.}
Executing a draft supplies evidence for three assessments: Lean syntax, the encoded semantics, and mathlib alignment. Their findings localize the repair. If a lemma requires an extra premise, the controller must distinguish a poor library match from a premise justified elsewhere in the source. The first diagnosis calls for another binding; the second calls for making the dependency explicit. Adding the premise solely to close the goal would leave the source critic's objection unresolved.

\paragraph{Deciding what the evidence warrants.}
The consistency workflow reconstructs the meaning of the compiled artifact and compares findings on formal validity, source fidelity, and library coherence. The acceptance workflow also examines proof reasoning and non-vacuity. An accepted proof can therefore coexist with an open objection to the encoded claim. The proposed policy retains a draft while required evidence is missing (Appendix~\ref{app:contracts}). At a different scale, the reflection workflow examines a trajectory, proposes a change to the procedure, and tests it against a baseline of previously successful cases before deciding whether to adopt it.

The December 2026 architecture inventory counts 302 stages across 16 workflows. Their named stages reference 180 of 195 skills, with 69 skills shared across workflows. Of the 302 stages, 83 are classified as checking or critique and 60 as extraction or representation. These design counts describe the available workflow structure. Section~\ref{sec:skillstats} examines which components actually emitted events during evaluation.

\section{Demonstration}
\label{sec:demonstration}

The \href{https://neuro-symbolic-ai.net/resources/mathformer/demo/}{online demonstration} lets autoformalization researchers and developers trace a recorded workflow from informal argument to checked proof. It opens with the identity $1+3+\cdots+(2n-1)=n^2$, shown as theorem statements in Lean and Isabelle and as a symbolic sum in SymPy. An interactive diagram explains the reasoning stages behind the autoformalization process. Selecting \emph{reverse informalization}, for example, explains how restating a formal declaration in prose lets a critic compare its assumptions and conclusion with the source. The supporting workbench video demonstrates the draft, execute, and refine cycle on Schur's inequality.

\begin{figure}[t]
\centering
\includegraphics[width=\columnwidth,trim=0bp 0bp 225bp 0bp,clip]{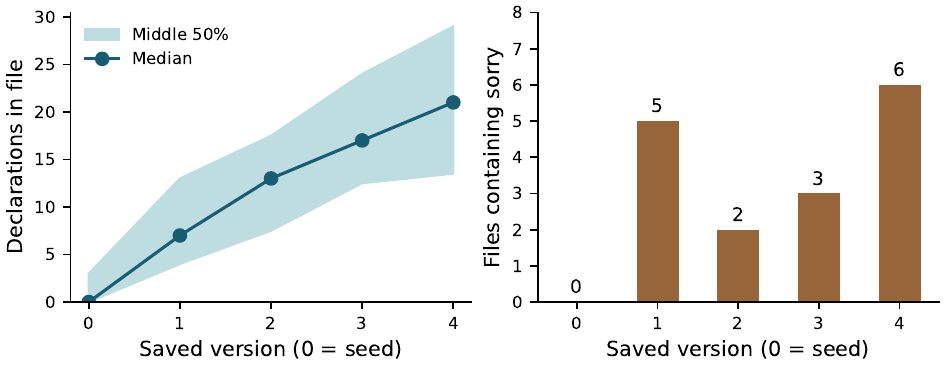}
\caption{Declaration counts across 75 runs with five saved versions. The line shows the median and the band the middle 50\%.}
\label{fig:rounds}
\end{figure}

\paragraph{Replaying a workflow.}
Choosing one of the three cases opens its source, event history, and generated Lean file. Readers can replay the history in order or select a stage to jump to its first recorded event. Selecting a timestamp highlights the corresponding operation. 

\paragraph{Reading the results against the source.}
The Hille--Yosida source formulates when a linear operator generates a strongly continuous semigroup. The output explains that the algebraic semigroup declarations found during library search say nothing about continuity of the operator orbits. Lines 165--185 define the general and contraction formulations, then prove that the contraction formulation coincides with the general one at $\omega=0$ and $M=1$. 

In the odd-number example, lines 19--26 show how separating the last summand makes the induction hypothesis applicable. In the charged-particle example, lines 57--64 make the expanded Euler--Lagrange equation and $F_x=ma_x$ explicit hypotheses. The formal proof uses those hypotheses to derive the $x$-component of the force balance by algebraic cancellation.

\section{Evaluation}
\label{sec:protocol}

\paragraph{Corpus.}
We evaluate 59 English Wikipedia articles and 57 ICML 2025 papers on mathematical results in machine learning. The collections cover expository and research writing. A separate model-assisted inventory identified 1,293 and 2,114 candidate mathematical units, including 12 and 283 lemmas, respectively.

\paragraph{Baseline.}
We use single-call direct generation as the baseline. Both methods use GPT-6.1 Terra at medium reasoning effort and are scored by the same Lean check. 

\paragraph{Unit of analysis and measures.}
Each method contributes one final file per document. The primary outcome is the proportion of all 116 files that compile with warnings treated as errors. We compare outcomes within document pairs. Appendix~\ref{app:empirical} reports calls, token use, and elapsed time. 

\label{sec:results}
\paragraph{Strict compilation outcomes.}
Mathformer passed on 91 of 116 documents (78.4\%), compared with 40 (34.5\%) for direct generation, a gain of 43.97 percentage points (exact two-sided McNemar $p=2.24\times10^{-10}$). Mathformer passed on 60 of the 76 documents where direct generation failed. The gain appears in both collections at the methods' respective inference budgets (Table~\ref{tab:compilation}).

\begin{table}[t]
\centering\small
\setlength{\tabcolsep}{2pt}
\begin{tabular}{@{}lrrrrrr@{}}
\toprule
Source & $N$ & Both & MF only & Base only & Neither & Gain \\
\midrule
Wikipedia & 59 & 16 & 28 & 5 & 10 & +38.98 \\
ICML & 57 & 15 & 32 & 4 & 6 & +49.12 \\
\midrule
Pooled & 116 & 31 & 60 & 9 & 16 & +43.97 \\
\bottomrule
\end{tabular}
\caption{Paired strict compilation outcomes. MF denotes Mathformer and Base denotes direct generation. Gain in percentage points is the difference between exclusive-pass counts divided by the number of documents ($N$).}
\label{tab:compilation}
\end{table}

\paragraph{The gain extends to files containing theorems.}
A file consisting entirely of definitions can pass Lean. We therefore applied a stricter, post-hoc criterion, where the final file must pass and the output must identify at least one theorem declaration. Mathformer met this criterion on 88 documents and direct generation on 40, a difference of 41.38 percentage points. Of the 60 documents that passed only with Mathformer, 59 contained a theorem declaration.

Across all passing files the audit counted an estimated 402 theorem with Mathformer and 135 with direct generation. On the 31 documents where both compiled, the totals were nearly equal (109 and 107). On documents where only one method compiled, the corresponding totals were 293 and 28. Thus 265 of the 267 additional theorem declarations came from differences in which documents produced compiling files. This is a gain in the range of documents yielding theorem-bearing output. 

\paragraph{Monotonic improvements.} Version trails during the autoformalization show gains through the multiple refinement cycles: among 41 documents with a single saved version, 23 passed only with Mathformer and none only with direct generation.

Across all 75 five-version runs, the median declaration count rose from zero at the seed to 21 at the final version (Figure~\ref{fig:rounds}). The appendix reports the resource use for both configurations.

The Gram matrix article shows what successive revisions contributed. The recorded draft began with a symmetry claim. A later version added definitions of the inner-product Gram matrix and its determinant, then encountered a parsing error. Opening the notation scope exposed a remaining goal about an entry of the identity matrix. Adding \texttt{Matrix.one\_apply} to the simplifier closed that goal while preserving the theorem statements. 

\paragraph{Reasoning event distribution.}
\label{sec:skillstats}
Throughout the evaluation we recorded distinct 28,446 reasoning events. The median document generated 252 events (interquartile range 225--269, range 167--278). The mathlib concept mapper emitted 17,268 of the listed events (61.6\%), followed by the autoformalization controller (1,917), the Lean consistency-report controller (1,508), and the hard-critique agent (1,296). The grounding workflow distinguishes retrieval, checking a candidate, and assessing coverage. 

\begin{table}[htbp]
\centering\small
\begin{tabular}{@{}lrr@{}}
\toprule
Source of guidance & Annotations & Documents \\
\midrule
Source alignment & 277 & 116 \\
Theorem prover & 188 & 75 \\
Mathlib alignment & 125 & 79 \\
Semantic critique & 123 & 72 \\
Interface design & 65 & 53 \\
Dependency context & 63 & 49 \\
\bottomrule
\end{tabular}
\caption{Reasoning distribution across 116 documents. The last column counts distinct documents with each label.}
\label{tab:reasoningtypes}
\end{table}

Table~\ref{tab:reasoningtypes} summarises 841 annotations across 416 saved versions, including initial drafts. A separate classification identified syntax repair in 130 versions and supporting-library additions in 100.

\paragraph{Remaining failures.}
Of 25 failures, 24 achieved maximum Mathlib concept coverage. Table~\ref{tab:diagnostic-outcomes} reports grounding, compatibility, consistency, and proof placeholders by compilation outcome.

\begin{table}[htbp]
\centering\small
\setlength{\tabcolsep}{2pt}\begin{tabular}{@{}>{\raggedright\arraybackslash}p{.52\linewidth}rr@{}}
\toprule
Recorded condition & \shortstack{Pass\\($n=91$)} & \shortstack{Fail\\($n=25$)}\\
\midrule
Compatibility target met & 81 & 0\\
Consistency target met & 67 & 2\\
Mathlib concept coverage score of 100 & 75 & 24\\
Final recorded round free of \texttt{sorry} & 91 & 19\\
\bottomrule
\end{tabular}
\caption{Native Mathformer diagnostics by final strict compilation outcome. Each row counts documents satisfying its condition.}
\label{tab:diagnostic-outcomes}
\end{table}

\begin{table}[t]
\centering\small
\setlength{\tabcolsep}{2pt}
\begin{tabular}{@{}lccccc@{}}
\toprule
System & G & D & V & S & C \\
\midrule
LeanSearch~\citep{leansearch}            & $\circ$ & --- & --- & --- & --- \\
DSP~\citep{dsp}     & $\circ$ & $\circ$ & $\checkmark$ & --- & $\circ$ \\
Lean--Mathematica~\citep{leanmm}         & --- & --- & $\checkmark$ & $\checkmark$ & $\circ$ \\
MASA~\citep{masa}                        & $\circ$ & --- & $\circ$ & --- & $\checkmark$ \\
PaperFormalizer~\citep{paperformalizer}   & $\checkmark$ & $\checkmark$ & $\checkmark$ & --- & $\checkmark$ \\
Paper2Lean~\citep{paper2lean}            & $\checkmark$ & $\checkmark$ & $\checkmark$ & --- & $\checkmark$ \\
\midrule
\textbf{Mathformer} & $\checkmark$ & $\checkmark$ & $\checkmark$ & $\checkmark$ & $\checkmark$ \\
\bottomrule
\end{tabular}
\caption{Documented capabilities for grounding (G), dependency expansion (D), formal verification (V), symbolic computation (S), and inference-time control (C). $\checkmark$ built in, $\circ$ narrower support, --- unreported.}
\label{tab:comparative-appraisal}
\end{table}

\paragraph{Within-document resource ratios.}
For the median document, Mathformer used 14.35 times as many tokens and took 5.72 times as long as direct generation.

\section{Related Work}
\label{sec:related}

Table~\ref{tab:comparative-appraisal} summarises documented capabilities. LeanSearch retrieves Mathlib declarations from informal queries~\citep{leansearch}, while Draft, Sketch, and Prove uses Isabelle automation to discharge conjectures generated from a given formal statement and informal proof~\citep{dsp}. Lean--Mathematica combines symbolic computation with proof checking~\citep{leanmm}.

PaperFormalizer builds a dependency graph and asks authors to approve changes to meaning~\citep{paperformalizer}. Paper2Lean propagates assumptions across a paper and automates statement repair, followed by a human audit~\citep{paper2lean}. MASA uses prover diagnostics and semantic critics to revise candidate statements~\citep{masa}. Mathformer uses findings to select which part of the formalization to revisit: the statement, library binding, or proof. ProofNet and statement-equivalence benchmarks support evaluation of source correspondence~\citep{proofnet,reliable}.

\FloatBarrier
\section{Conclusion}
Real-world document-level autoformalization requires the controlled coordination of specialized reasoning steps. Mathformer provides a systematic framework to coordinate the multiple specialized steps involved in autoformalization, including the identification of mathematical dependencies, grounding over proof assistant libraries, supported by multiple critic-feedback refinement cycles. Across Wikipedia articles and ICML papers within the machine learning domain, Mathformer raised the strict file-compilation rate by 44 percentage points over single-call generation with the same model.  

\section*{Limitations}
The evaluation measures strict file compilation. Semantic fidelity and proof quality require separate assessment.

\section*{Acknowledgements}
Generative AI tools assisted with coding and manuscript editing. The authors take responsibility for the final paper.

\clearpage
\bibliography{references}

\clearpage
\appendix
\section{Architectural contracts and evidence semantics}
\label{app:contracts}

Figure~\ref{fig:architecture} summarises the architecture. The following contracts describe evidence exchange and acceptance in the Lean workflow.

\subsection{State and provenance}
The passage-level inference state $s_t^u$ is represented by extracted mathematical units, library mappings, candidate Lean declarations, compilation reports and semantic consistency assessments. Provenance links source passages to mathematical units, their dependencies and formal declarations. Grounding records library entities and imports; reverse informalisations support source correspondence. Unresolved prerequisites remain explicit obligations. Library availability and formal validity are assessed separately from semantic preservation: a verified library declaration need not express the source claim.

\subsection{Stage interfaces and feedback}
Table~\ref{tab:stage-interfaces} summarises the artifacts exchanged between stages of the Lean autoformalization workflow. Each stage receives a set of artifacts and returns candidate outputs, validation findings, or both. Findings from unsuccessful operations are retained as evidence to guide subsequent refinement.

\begin{table*}[t]\centering
\small
\begin{tabular}{@{}>{\raggedright\arraybackslash}p{.17\linewidth}>{\raggedright\arraybackslash}p{.35\linewidth}>{\raggedright\arraybackslash}p{.39\linewidth}@{}}
\toprule
Stage & Input artifacts & Output artifacts and evidence \\
\midrule
Intake and expansion & Source passages and notation & Anchored mathematical units, dependencies and proof obligations \\
Grounding and premise selection & Mathematical units and library candidates & Verified library mappings, selected premises and required imports \\
Drafting and execution & Proof obligations, premises and imports & Formal declarations, candidate proofs and compiler diagnostics \\
Critique and refinement & Candidate artifacts, source passages and diagnostics & Critic findings, proposed repairs and revalidation results \\
Acceptance & Candidate versions, judgments and obligations & Acceptance decision, unresolved obligations and execution records \\
Reflection and reuse & Execution histories and candidate library artifacts & Workflow revisions, regression assessments and reviewed library declarations \\
\bottomrule
\end{tabular}
\caption{Stage interfaces in the Mathformer architecture, identifying the artifacts exchanged and the evidence produced during autoformalization.}
\label{tab:stage-interfaces}
\end{table*}

Three forms of feedback are distinguished according to the scope of revision. At the proof level, compiler diagnostics and critic findings guide local repairs. At the interpretation level, discrepancies between the source and its reverse informalization may require revising the formal statement or its library bindings before rechecking the proof. At the workflow level, evidence from previous executions informs proposed procedural changes, which are evaluated against previously successful cases before adoption.

\subsection{Acceptance criteria and terminal decisions}

Each judgment records a validation criterion, an outcome (\emph{pass}, \emph{fail} or \emph{unknown}), and supporting evidence associated with a specific artifact version. Mathformer provides checks for compilation, source alignment, library grounding, non-vacuity, consistency and the presence of proof scaffolding. These checks address distinct properties of a candidate. For example, a semantic critic may identify an omitted quantifier even when Lean accepts the declaration.

Under the proposed acceptance policy, a revision is admissible only if it satisfies its local validation criterion, preserves previously satisfied mandatory checks, remains within configured regression tolerances and introduces no new blocking findings.

The policy distinguishes three terminal statuses: \emph{complete}, when all mandatory checks and acceptance thresholds are satisfied and no high-severity obligations remain unresolved; \emph{draft}, when relevant evidence or proof obligations remain outstanding; and \emph{blocked}, when repeated refinement attempts fail to resolve an identified obstacle within the available computational budget.

In the present evaluation, strict Lean compilation was used as the primary outcome measure. The available evidence is insufficient to establish whether all conditions for complete autoformalization were satisfied across the corpus.

\subsection{Revision and closure of inference obligations}
An unresolved goal may require proof repair, or revision of an unsuitable library binding or source interpretation. In the Gram matrix example (Section~4), modifying the simplification procedure discharged an obligation without changing the theorem statements. Changes to assumptions, conclusions or bindings require revalidation of dependent judgments. The interpretation and proof cycles can close independently and reopen when revisions invalidate their evidence.
\section{Refinement diagnostics and source inventories}
\label{app:empirical}
\paragraph{Reproducibility and resource accounting.}
Each source document was assigned a unique case identifier. Both approaches used GPT-6.1 Terra at medium reasoning effort, Lean 4.24.0 and the same Mathlib revision (\texttt{f897ebcf72cd}). Mathformer was configured to perform a single formalization cycle with up to four refinement iterations. Final artifacts were evaluated using the same strict compilation procedure, with warnings treated as errors.

Resource consumption was measured in terms of model calls, tokens and elapsed time per document. Input and output token counts included cached and reasoning tokens, respectively. Resource totals were restricted to evaluation cases. Since direct generation used ten workers and Mathformer five, and the overall Mathformer execution time included preprocessing, elapsed times were compared within document pairs rather than across complete runs.

\subsection{What do the refinement traces tell us?}
\label{sec:diagnostics}
Each Mathformer run records its mapped mathlib concepts and the Lean files it produced at successive rounds. A compatibility assessment checks how the candidate fits the library environment, with a target score of 100 in all runs. A separate consistency review examines the agreement between the candidate and the intended mathematics. We use the target-met indicators recorded by each review. We matched all 116 native reports to their strict compilation outcomes by document identifier. Table~\ref{tab:diagnostic-outcomes} compares these judgments with final compilation. All 81 runs that met the compatibility target passed. Two files met the consistency target and still failed compilation. Both assessments draw on evidence collected during the same run.

The Mathlib concept score illustrates a limit of library grounding. Of the 25 failed documents, 24 received the maximum score. Identifying a library counterpart for a mathematical concept still leaves the task of applying it with the right types, hypotheses and proof. Likewise, 19 failed runs had no \texttt{sorry} placeholders in their last recorded round. The number of rounds also reflects how the workflow handled a case. Counting the seed as round zero, 39 of 41 single-version runs passed, compared with 52 of 75 runs that produced five versions. These are groups formed during execution, so their pass rates cannot establish the effect of adding a refinement round.

\paragraph{Source and output inventories.}
The source inventory identified 3,407 candidate formalizable units, including 1,293 across the 59 Wikipedia articles and 2,114 across the 57 ICML papers. The median document contained 19 and 34 units in the two collections, respectively. The inventory includes definitions, theorems, lemmas, corollaries, propositions, identities and constructions. A separate reference inventory identifies a minimum of 467 units. The larger count estimates the extent of formalizable material. The smaller count records individually identified examples. Mapping either inventory to faithful Lean declarations requires a separate assessment.

The output audit estimates 1,373 generated declarations for direct generation and 1,827 for Mathformer. Restricting the count to files that passed yields 424 and 1,292 declarations, respectively, including 135 and 402 theorems. A Lean declaration may implement a helper or a consequence of a source claim, and a single source claim may require several declarations. Dividing either output count by 3,407 would therefore assign a coverage meaning that the evaluation did not measure.

\begin{center}
\begin{minipage}{\linewidth}
\centering
\includegraphics[width=\linewidth]{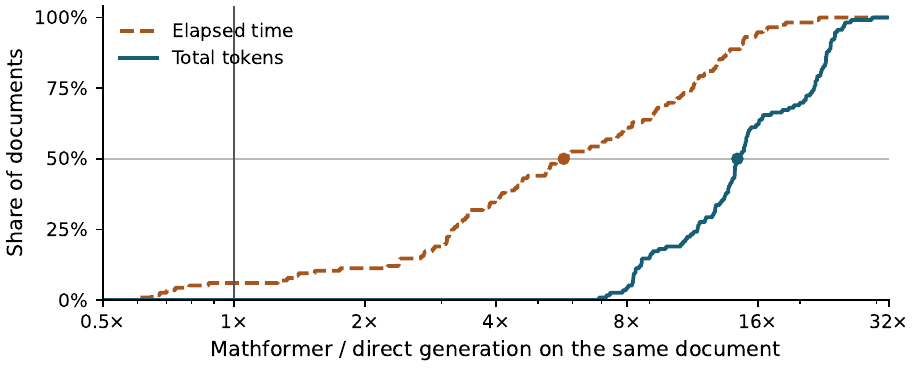}
\captionsetup{hypcap=false}
\captionof{figure}{Paired resource use across 116 documents. At any horizontal value, the curve gives the fraction of documents whose Mathformer-to-direct ratio is at or below that value. Dots mark medians. A ratio of one denotes equal consumption.}
\label{fig:resources}
\end{minipage}
\end{center}

\end{document}